\documentclass[letterpaper]{article} 
\usepackage[preprint]{aaai2027}  
\usepackage[hyphens]{url}  
\usepackage{graphicx} 
\usepackage{natbib}  
\usepackage{caption} 
\usepackage{booktabs}
\usepackage{multirow}
\usepackage{amsmath,amssymb}
\usepackage{xspace}
\usepackage{multicol}
\newcommand{\recent}{\ensuremath{\mathit{recent}}\xspace}
\newcommand{\sink}{\ensuremath{\mathit{sink}}\xspace}
\newcommand{\oldA}{\ensuremath{\mathit{old}_{A}}\xspace}
\newcommand{\selfmem}{\ensuremath{\mathit{self}}\xspace}
\newcommand{\method}{\textsc{SpectralMemory}\xspace}
\newcommand{\methodabbr}{\textsc{SpecMem}\xspace}

\newcommand{\aris}{\textsc{ARIS-256}\xspace}
\title{SpectralMemory: Frequency-Aware Cache Control for Interactive Autoregressive Video Generation}
\author{
    Jia Li\textsuperscript{\rm 1}, Xiaomeng Fu\textsuperscript{\rm 2}\corresponding
}
\affiliations{
    \textsuperscript{\rm 1}The University of Hong Kong\\
    \textsuperscript{\rm 2}University of Chinese Academy of Sciences
}

\begin{document}

\maketitle

\begin{abstract}
\spaceskip=.24em plus .125em minus .11em\relax
Interactive autoregressive video generation requires balancing prompt responsiveness
with temporal consistency. Retaining the key-value (KV) cache can hinder adaptation
to a new prompt, whereas clearing it can disrupt visual continuity. Existing cache
management strategies primarily focus on compressing or selectively retaining
historical information. However, the roles of different memory sources in video
generation remain poorly understood. By analyzing attention outputs across heads and
denoising steps, we uncover a \emph{spectral division of labor} among memory sources.
Persistent sink memory primarily provides low-frequency information that supports
global structure, whereas recent memory contributes relatively more high-frequency
details that help maintain local continuity. Attention to the current block increases
with motion magnitude. Motivated by these findings, we propose \mbox{\method}, a
training-free method that selectively attenuates high-frequency components in
persistent sink values and low-frequency components in pre-switch short-term memory. The
attenuation strength adapts to the semantic distance between prompts. We further
introduce \aris, a dedicated benchmark for interactive video generation comprising
256 prompt pairs across seven representative scenarios, from local object edits to
complete scene changes. It jointly evaluates prompt adoption, source retention, and
transition smoothness with scenario-specific weights.
\method achieves the highest ARIS scores on both Self-Forcing and LongLive,
outperforming native caching by 2.0 and 2.4 points, respectively. Our work
establishes spatial frequency as a complementary dimension to temporal position in
autoregressive cache management, enabling finer control over the trade-off between
prompt responsiveness and temporal consistency.
\end{abstract}

\section{Introduction}
\label{sec:intro}

Autoregressive (AR) video diffusion models generate long videos block by block, allowing users to revise the text prompt during generation. A bounded key--value (KV) cache stores features from earlier frames to maintain temporal consistency. When the prompt changes, the model must quickly adapt to the new instruction while preserving visual attributes and motion that remain consistent with both prompts.

In AR video generation, cache policies often select which frames to retain based on their temporal positions. Self-Forcing~\citep{selfforcing2024} uses a sliding window of recent frames, while LongLive~\citep{longlive2026} also retains the initial block (\sink). After a prompt switch, a single cache entry may encode both visual cues needed for continuity and content that conflicts with the new prompt. Temporal selection alone offers limited control over the relative contributions of these features to subsequent frames.

We analyze the attention output from each memory source and uncover a \emph{spectral division of labor}. While \sink primarily provides low-frequency information about global scene structure, the immediately preceding block (\recent) contributes relatively more high-frequency detail that supports local continuity. As motion increases, the model attends less to \recent and more to the current block (\selfmem). These findings suggest that cache updates should depend jointly on \mbox{memory source and spatial frequency.}

\begin{figure*}[t]
\centering
\captionsetup{skip=6pt}
\includegraphics[width=\textwidth]{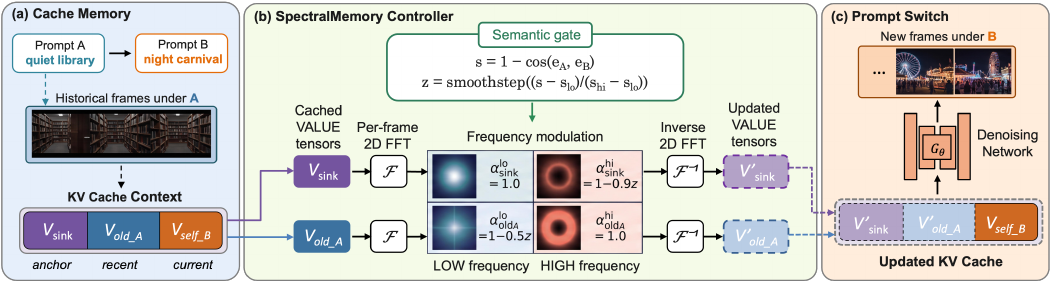}
\caption{Overview of SpectralMemory for interactive autoregressive video generation.
(a)~Upon a prompt switch \(A\rightarrow B\), the KV cache comprises persistent
memory (\(\mathit{sink}\)), pre-switch short-term memory (\(\mathit{old}_A\)),
and the current block (\(\mathit{self}_B\)).
(b)~SpectralMemory applies source-specific spectral modulation to cached value
tensors, selectively attenuating the high-frequency components of
\(V_{\mathit{sink}}\) and the low-frequency components of \(V_{\mathit{old}_A}\).
A semantic gate \(z\), derived from the cosine distance between the CLIP text
embeddings of prompts \(A\) and \(B\), controls the modulation strength.
(c)~The pretrained denoiser operates on the updated values
\(V'_{\mathit{sink}}\) and \(V'_{\mathit{old}_A}\), preserving all keys,
cache membership, and \(V_{\mathit{self}_B}\).}
\label{fig:overview}
\end{figure*}

Building on this spectral division of labor, we propose \method, a training-free approach to KV cache management for interactive video generation. As shown in Figure~\ref{fig:overview}, \method decomposes the value tensors cached under the previous prompt into low- and high-frequency components. In \sink, we attenuate high frequencies to suppress obsolete details while preserving global structure. In pre-switch short-term memory (\oldA), we attenuate low frequencies to reduce the influence of the previous scene layout while preserving local detail. A semantic gate scales both updates according to the cosine distance between the CLIP text embeddings of the two prompts. By modifying only the values, \method controls the information retrieved from each cache entry without altering the \mbox{keys or the set of retained frames.}

The text-to-video protocols in VBench~\citep{vbench2023} and VBench++~\citep{vbenchlong2024} focus on the quality of videos generated from a single prompt. They do not systematically assess how models adapt to prompt changes across diverse interactive scenarios, from gradual transitions within a scene to hard cuts between scenes. To address this gap, we introduce \aris, a dedicated benchmark comprising 256 prompt pairs across seven scenarios. \aris jointly evaluates prompt adoption, source retention, and transition smoothness using scenario-specific weights.

On \aris, \method achieves the best overall performance on both backbones. Relative to native caching, it improves the ARIS score from 57.2 to 59.2 on Self-Forcing and from 60.4 to 62.8 on LongLive. On hard cuts, the corresponding gains reach 16.0 and 18.9 points, while ARIS scores remain within 0.1 point of native caching on scene continuations and object or property edits. These results suggest that adjusting cached values by memory source and spatial frequency improves the balance between prompt responsiveness and visual continuity.

Our contributions are threefold:
\begin{itemize}
\renewcommand{\labelitemi}{$\bullet$}
\item We present a systematic analysis of memory retrieval across attention heads and denoising steps in AR video diffusion. Our findings reveal a \emph{spectral division of labor} in which persistent memory primarily contributes low-frequency scene structure, while recent memory provides relatively more high-frequency detail.
\item We propose \method, a training-free controller that extends KV cache management from selecting frames by temporal position to controlling the spatial frequency content of their cached representations. To balance prompt responsiveness and visual continuity, the controller selectively attenuates different frequency bands in persistent and pre-switch short-term memory according to the semantic distance between prompts. By modifying only cached values, \mbox{\method} preserves attention keys, cache membership, and the \mbox{pretrained generation pipeline.}
\item We establish \aris, a scenario-stratified benchmark for interactive prompt switching in AR video generation. \method achieves the highest ARIS scores on both Self-Forcing and LongLive, outperforming native caching by 2.0 and 2.4 points, respectively.
\end{itemize}

\section{Related Work}
\label{sec:related}

\paragraph{Long video generation.} Inference-time approaches extend video duration via noise rescheduling~\citep{freenoise2024}, diagonal denoising~\citep{fifodiffusion2024}, or frequency-domain blending of global and local features~\citep{freelong2024}. In autoregressive video generation~\citep{diffusionforcing2024,selfforcing2024}, temporal consistency depends on how models retain and reuse information from previously generated frames. \mbox{StreamingT2V}~\citep{streamingt2v2025} uses recent frames as short-term memory to smooth transitions between segments and a fixed anchor frame as long-term memory to preserve object and scene appearance. At a prompt switch, LongLive's \mbox{KV-Recache}~\citep{longlive2026} re-encodes past frames under the new prompt but offers limited control over the relative influence of features within each cached frame.

\paragraph{KV cache management.} StreamingLLM~\citep{streamingllm2023} limits cache growth in language models by retaining initial attention sinks and a sliding window of recent tokens. H$_2$O, Scissorhands, and SnapKV select tokens for retention based on attention scores~\citep{h2o2023,scissorhands2023,snapkv2024}. In AR video diffusion, \mbox{FadeMem}~\citep{fademem2026} shows that temporal correlations decay faster at high spatial frequencies than at low frequencies. It therefore merges older KV blocks over progressively longer intervals while retaining recent history at finer temporal resolution. Temporal stability alone, however, does not determine which visual features should persist across a prompt switch.

\paragraph{Interactive prompt switching.} Text-guided editing methods use attention control to preserve visual structure in images~\citep{prompttoprompt2023,masactrl2023} and videos~\citep{fatezero2023,videop2p2024,flatten2024}. Video editors also use the source sequence as a temporal reference~\citep{tuneavideo2023,tokenflow2024,rave2024,vidtome2024}. DiTCtrl~\citep{ditctrl2024} extends attention control to multi-prompt video generation through mask-guided KV sharing across adjacent segments. In interactive AR generation, models must adapt to prompt changes using only past frames as visual context. \mbox{Echo-Forcing}~\citep{echoforcing2026} sets the decay rate of each previously cached token based on local feature differences between scenes. This spatially adaptive decay does not explicitly distinguish between low-frequency scene structure and high-frequency detail.

\paragraph{Video benchmarks.} FETV~\citep{fetv2023} evaluates text-to-video models across prompt categories, while \mbox{EvalCrafter}~\citep{evalcrafter2024} assesses visual quality, motion, and text--video alignment. VBench and VBench++~\citep{vbench2023,vbenchlong2024} measure subject and background consistency across frames. MPVBench~\citep{ditctrl2024} evaluates multi-prompt generation across ten transition types, measuring prompt adherence and transition smoothness. \mbox{These metrics} do not capture the varying degrees of source retention required across scenarios.
\section{Method}
\label{sec:method}

\subsection{Spectral Roles in AR Memory}
\label{sec:analysis}

We investigate the functional specialization of memory sources in AR video diffusion through a spectral analysis of attention outputs. Specifically, we characterize the spatial frequency content retrieved from each memory source across attention heads and denoising steps, and examine how the allocation of attention among these \mbox{sources varies with motion magnitude.}

\paragraph{Analysis setup.} We analyze attention in Self-Forcing \citep{selfforcing2024}. Its Wan2.1-T2V-1.3B backbone~\citep{wan2025} comprises 30 transformer layers, each with 12 attention heads. We retain the initial three-frame block throughout generation and use a local attention window of 21 latent frames. For each of 100 prompts from MovieGenVideoBench~\citep{moviegenbench2024}, we generate 84 latent frames with a fixed random seed of 42.

To characterize memory retrieval at different temporal distances, we examine three representative sources of attention, each spanning three latent frames. The initial block (\sink) provides persistent memory, the immediately preceding block (\recent) represents short-term history, and the current block (\selfmem) captures within-block dependencies. We compute attention weights over all visible tokens and report the attention mass assigned to each selected source. Intervening historical blocks contribute to the attention normalization but are excluded from the reported source-specific statistics.

\paragraph{Spectral analysis.} Cached representations contribute to generation through attention-weighted aggregation. To characterize the spectral properties of the retrieved information, we analyze the contribution of each memory source to the attention output. For each attention head, we denote by $R_g$ the attention-weighted sum of value vectors from source $g\in\{\mathit{sink},\mathit{recent},\mathit{self}\}$. We reshape $R_g$ onto the latent spatial grid and apply a two-dimensional Fourier transform to obtain its spatial spectrum $\widehat{R}_g$. The DC fraction measures the proportion of spectral energy \mbox{concentrated at zero spatial frequency},
\begin{equation}
\mathrm{DCfrac}(R_g) = \frac{|\widehat{R}_g(0,0)|^2}{\sum_{u,v}|\widehat{R}_g(u,v)|^2}.
\label{eq:dcfrac}
\end{equation}

To quantify the relative spectral bias between memory sources, we define the \textbf{DC gap} as $\mathrm{DCfrac}(R_{\mathit{sink}})-\mathrm{DCfrac}(R_{\mathit{recent}})$. A positive gap indicates that the \sink readout contains a greater proportion of spatially uniform information than the \recent readout.

\paragraph{Analysis metrics and statistical protocol.} We quantify the spatial distribution of attention using the participation ratio (Appendix~\ref{app:probe}), which measures the effective number of attended tokens within each frame. To examine how memory retrieval varies with motion, we quantify the motion magnitude of each autoregressive block by the mean absolute difference between its final two latent frames. We stratify blocks into motion quintiles within each prompt and compute the mean attention mass assigned to each memory source in each quintile. To characterize changes throughout denoising, we track the DC gap and source-specific attention mass at five matched timesteps from noisy to clean. All 95\% confidence intervals are \mbox{estimated via prompt-level bootstrap.}

\begin{figure*}[t]
\centering
\includegraphics[width=\textwidth]{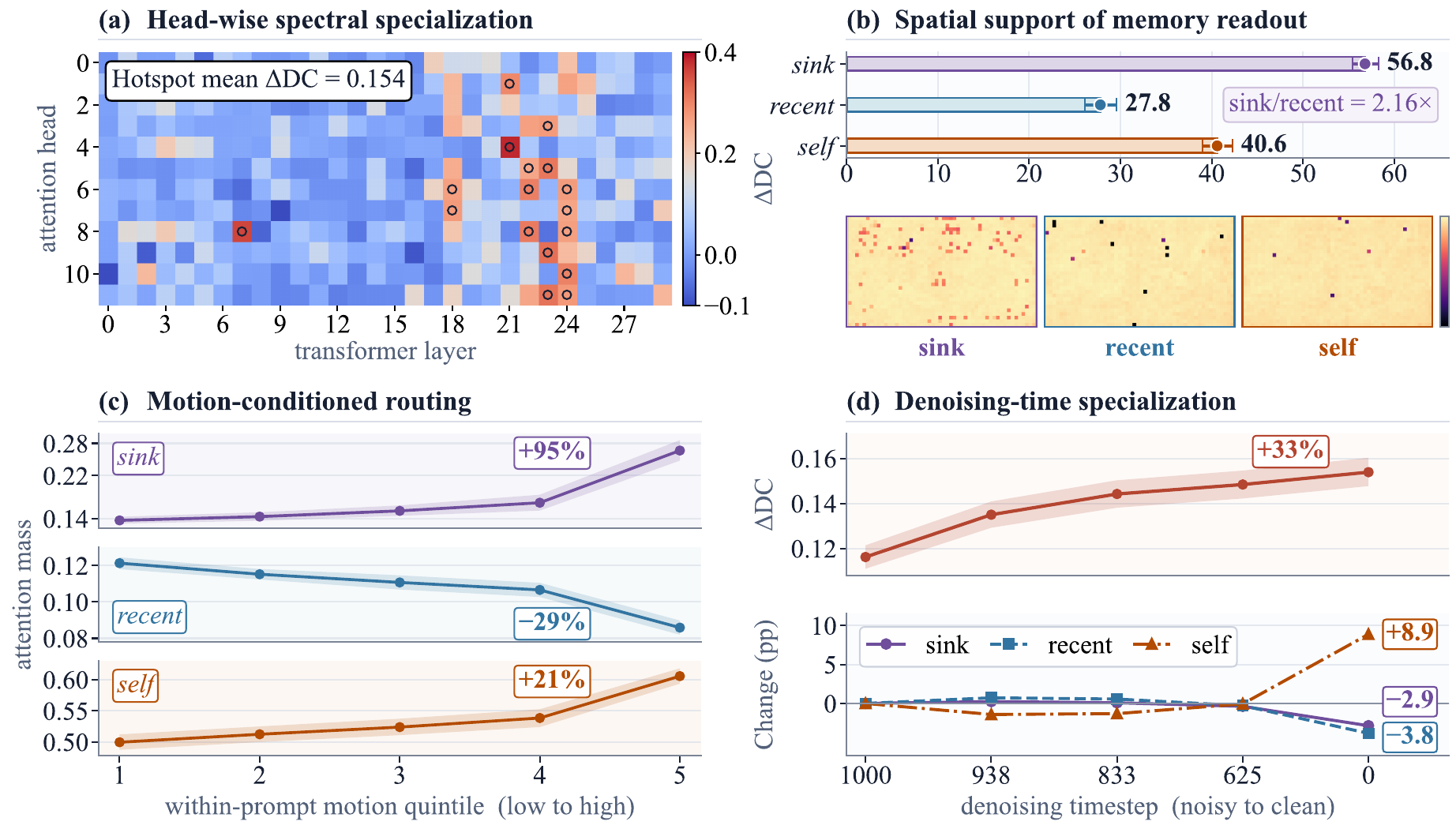}
\caption{Attention readouts across 100 prompts reveal a spectral division of labor in AR video diffusion. Persistent memory (\sink) primarily contributes low-frequency scene structure, whereas recent memory (\recent) provides relatively more high-frequency detail.
(a)~Per-head DC gap ($\Delta\mathrm{DC}$). Circles mark heads with $\Delta\mathrm{DC}>0.25$ and \sink attention mass above $0.10$. The hotspot mean ($0.154$) is computed over all heads in layers 18 and 21--24.
(b)~Mean query-level effective token counts per~source~frame~(top), with a mean per-prompt $\mathit{sink}/\mathit{recent}$ ratio of $2.16\times$, and representative spatial attention maps for L22H06 (bottom).
(c)~Attention mass by source and relative changes from the lowest to the highest within-prompt motion quintile.
(d)~DC gap across denoising steps (top) and changes in attention mass relative to the noisiest step (bottom, in percentage points).
Bands and error bars show 95\% prompt-level bootstrap CIs.}
\label{fig:mechanism}
\end{figure*}

\paragraph{Observation 1. Spectral division of labor.}
Figure~\ref{fig:mechanism}(a) shows that the \sink readout has a higher DC fraction than the \recent readout in a subset of attention heads concentrated in layers 21--24. Head~8 in layer~7 (L07H08) also exhibits a large DC gap and assigns substantial attention to \sink. Across the five hotspot layers $\{18,21,22,23,24\}$, the mean DC gap is $0.154$ (95\% CI $[0.148, 0.160]$).

As shown in Figure~\ref{fig:mechanism}(b),
the effective number of attended tokens averages $56.8$ for \sink and $27.8$
for \recent, with a mean per-prompt ratio of $2.16\times$.
The higher DC fraction of the \sink readout may reflect spatial averaging over a broader region of each frame. Together, these findings suggest that \sink helps preserve global scene structure, whereas \recent contributes relatively more local detail. Appendices~\ref{app:maps} and~\ref{app:rope} examine spatial attention across heads and the effect of rotary position embeddings on the DC gap, respectively.

\paragraph{Observation 2. Motion and attention allocation.}
From the lowest to the highest motion quintile, attention mass rises from $0.500$ to $0.606$ for \selfmem and from $0.137$ to $0.267$ for \sink, but falls from $0.121$ to $0.086$ for \recent (Figure~\ref{fig:mechanism}(c)). Prompt-level correlations show the same trends.

In a windowed temporal Fourier analysis (Appendix~\ref{app:temporal}), dynamic energy correlates positively with attention to \selfmem ($r=+0.322$). Attention to \recent decreases with frame-to-frame motion but is nearly uncorrelated with the fraction of dynamic energy at high temporal frequencies ($r=+0.009$). Both analyses suggest greater reliance on the current block \mbox{as motion magnitude increases.}

\paragraph{Observation 3. Spectral specialization during denoising.}
The DC gap between \sink and \recent increases steadily across the five sampled timesteps, from $0.116$ to $0.154$ ($+33\%$, Figure~\ref{fig:mechanism}(d)). From the noisiest to the final step, attention mass rises by $8.9$ percentage points for \selfmem and falls by $3.8$ and $2.9$ points for \recent and \sink, respectively. Spectral specialization peaks at the final step, when attention to both \sink and \recent is lowest.

\paragraph{Implications for cache control.}
Our findings suggest that KV cache policies should determine both which past frames to retain and which spatial frequency components to preserve in each frame's cached representation. Motivated by the distinct spectral roles of \sink and \recent, \mbox{\method} applies source-specific gains to the low- and high-frequency components of cached value tensors. To accommodate varying requirements for visual continuity across prompt switches, a semantic gate modulates the attenuation strength according to \mbox{the semantic distance between prompts.}
\subsection{Source-Conditioned Spectral Cache Control}
\label{sec:control}

\paragraph{KV cache partitioning.}
We consider a single prompt switch $A\!\rightarrow\!B$ under the bounded KV cache policy of \S\ref{sec:analysis}. As shown in Figure~\ref{fig:overview}(a), the first block generated under $B$ ($\mathit{self}_B$) attends to two sources of historical context. Persistent memory (\sink) comprises the KV entries of the initial block, while pre-switch short-term memory (\oldA) comprises all non-sink entries generated under $A$ that remain in the sliding window. Motivated by the contribution of the immediately preceding block (\recent) to local visual detail observed in \S\ref{sec:analysis}, we preserve high-frequency components throughout \oldA. As the window advances, entries generated under $B$ gradually replace those \mbox{in \oldA, while \sink remains in the cache.}

\paragraph{Source-specific spectral modulation.}
Motivated by the source-specific spectral specialization observed in \S\ref{sec:analysis}, we modulate the spatial frequency content of cached value tensors before attention aggregation. For each source \mbox{$g\in\{\mathit{sink},\mathit{old}_A\}$}, let \mbox{$V_g\in\mathbb{R}^{F_g\times H\times W\times d}$} denote the cached value tensor, where $F_g$ is the number of cached frames, $H\times W$ is the latent grid size, and $d$ is the feature dimension. As shown in Figure~\ref{fig:overview}(b), we define the source-specific \mbox{spectral update for each cached frame as}
\begin{equation}
\begin{aligned}
\widehat V_g&=\mathcal{F}_{HW}(V_g),\\
G_g(z)&=\alpha_g^{\mathrm{lo}}(z)M_{\tau_g}
       +\alpha_g^{\mathrm{hi}}(z)(1-M_{\tau_g}),\\
V'_g&=\mathcal{F}_{HW}^{-1}\!\left(G_g(z)\odot\widehat V_g\right).
\end{aligned}
\label{eq:spectral-op}
\end{equation}
Here, $\mathcal{F}_{HW}$ denotes the two-dimensional spatial Fourier transform, and $M_{\tau_g}$ is a radial low-pass mask with cutoff $\tau_g$. The two-band gain $G_g(z)$ combines the low- and high-frequency gains $\alpha_g^{\mathrm{lo}}(z)$ and $\alpha_g^{\mathrm{hi}}(z)$, both controlled by the semantic gate $z$. The operator processes each frame and memory source independently. We apply the same modulation policy across all cache layers.

For fixed queries, keys, and attention masks, modifying the values changes the features aggregated by attention without altering the attention weights. \method therefore modulates only the cached values of \sink and \oldA, preserving all keys, cache membership, and entries generated under $B$. This update leaves the attention mask, positional encoding, and bounded cache policy unchanged.

\paragraph{Semantic gate.} Let $e_A$ and $e_B$ denote the CLIP text embeddings of prompts $A$ and $B$~\citep{clip2021}. We compute $z$ from their cosine distance $s$ as
\begin{equation}
\begin{aligned}
s&=1-\cos(e_A,e_B),\\
q&=\operatorname{clip}\!\left(
\frac{s-s_{\mathrm{lo}}}{s_{\mathrm{hi}}-s_{\mathrm{lo}}},0,1\right),\\
z&=q^2(3-2q).
\end{aligned}
\label{eq:semantic-gate}
\end{equation}
We set $s_{\mathrm{lo}}=0.25$ and $s_{\mathrm{hi}}=0.60$. The gate equals zero for $s\leq s_{\mathrm{lo}}$ and one for $s\geq s_{\mathrm{hi}}$, with cubic smoothstep interpolation between the two thresholds.

\paragraph{Asymmetric spectral gains.}
For each source $g$, we define the gain vector $\boldsymbol{\alpha}_g(z)=(\alpha_g^{\mathrm{lo}}(z),\alpha_g^{\mathrm{hi}}(z))$ as
\begin{equation}
\begin{aligned}
\boldsymbol{\alpha}_{\mathit{sink}}(z)&=(1,\;1-0.9z),\\
\boldsymbol{\alpha}_{\mathit{old}_{A}}(z)&=(1-0.5z,\;1).
\end{aligned}
\label{eq:band-policy}
\end{equation}
The semantic gate $z$ jointly controls both sources. For any $z>0$, attenuation per update is stronger for high frequencies in \sink than for low frequencies in \oldA. The complementary bands retain unit gain to preserve global scene structure in \sink and local detail in \oldA. When $z=0$, all gains equal one, leaving the cached values unchanged.

We fix the cutoff for persistent memory at $\tau_{\mathit{sink}}=0.25$. For \oldA, we decrease $\tau_{\mathit{old}_A}$ from $0.5$ to $0.1$ following a cosine schedule over the first four blocks after the switch.

\paragraph{Inference and complexity.}
At the switch, we encode prompts $A$ and $B$ once with CLIP to compute the semantic gate $z$. We then apply Eq.~(\ref{eq:spectral-op}) to \sink in a single update. Before generating each of the next four blocks, we apply the same operator to the remaining \oldA entries using the scheduled cutoff. Entries written under $B$ remain unchanged.

For source $g$, the spatial FFTs cost $\mathcal{O}(F_gHWd\log(HW))$ per layer per update. With a bounded cache and a fixed update schedule, the overhead per switch is independent of video length. This inference-only procedure preserves the pretrained backbone and sampler and requires no additional denoising steps, attention passes, or learned parameters.

\begin{table}[t]
\centering
\setlength{\aboverulesep}{1.4pt}\setlength{\belowrulesep}{1.6pt}\captionsetup{skip=5pt}
\setlength{\tabcolsep}{3.0pt}
\begin{tabular*}{\columnwidth}{@{\extracolsep{\fill}}lcccc@{}}
\toprule
 & \multicolumn{2}{c}{Prompt adoption} & \multicolumn{2}{c}{Source retention} \\
\cmidrule(lr){2-3}\cmidrule(l){4-5}
Cache policy & $C_B^{\mathrm{post}}$ & CLIP-dir & L-SSIM & DINO-corr \\
\midrule
Native cache & 0.287 & 0.061 & 0.499 & 0.855 \\
\oldA-H only & 0.307 & \textbf{0.122} & 0.400 & 0.661 \\
\sink-H only & 0.309 & 0.092 & 0.470 & 0.764 \\
\textbf{\methodabbr} & \textbf{0.321} & 0.118 & 0.483 & 0.723 \\
\bottomrule
\end{tabular*}
\caption{Spectral cache control on 10 validation prompts. H denotes high-frequency attenuation, and L-SSIM denotes \mbox{Layout-SSIM}. All metrics follow the evaluation protocol in Section~\ref{sec:aris}. Bold indicates the best prompt adoption scores.}
\label{tab:ablation}
\end{table}

\paragraph{Design comparison.}
Table~\ref{tab:ablation} shows that source retention is more sensitive to high-frequency attenuation in \oldA than in \sink. Across 10 validation prompts, the two single-source policies achieve nearly identical target-prompt alignment (\smash[t]{$C_B^{\mathrm{post}}$} of $0.307$ and $0.309$, respectively). High-frequency attenuation in \oldA, however, yields the lowest L-SSIM ($0.400$) and DINO-corr ($0.661$) scores among all four policies. This pattern is consistent with Observation~1, which suggests that recent memory contributes more to the retrieval of local visual detail than persistent memory does.

To preserve high-frequency detail in recent memory, \mbox{\method} attenuates low frequencies in \oldA and high frequencies in \sink. This asymmetric policy achieves the highest \smash[t]{$C_B^{\mathrm{post}}$} ($0.321$) and nearly matches the \mbox{CLIP-dir} of \mbox{$\mathit{old}_A$-H only} ($0.118$ vs.\ $0.122$). It preserves more of the source layout than either single-source policy (L-SSIM of $0.483$), while its DINO-corr score falls between those of the two policies. On the two hard-cut prompts in the validation set, \mbox{\method} improves \mbox{$C_B^{\mathrm{post}}$} from $0.247$ to $0.309$ and \mbox{CLIP-dir} from $+0.298$ to $+0.433$ relative to \mbox{$\mathit{sink}$-H only}. These results support conditioning KV cache updates on both memory source and spatial frequency to balance prompt responsiveness and visual continuity.
\section{\aris Benchmark}
\label{sec:aris}

Evaluating interactive video generation requires accounting for the varying degrees of visual continuity across prompt switches. While a local object edit typically requires preserving the surrounding scene, a hard cut calls for substantial changes to the visual context. We introduce \aris (AR Interactive Switching), a scenario-stratified benchmark that jointly evaluates prompt adoption, source \mbox{retention, and transition smoothness} according to the requirements of each switching scenario.

\paragraph{Scenario design.} \aris comprises 256 prompt pairs $(A,B)$, each specifying a single switch from source prompt $A$ to target prompt $B$. The benchmark spans seven scenarios (Table~\ref{tab:aris-scenarios}), with an emphasis on switches that require preserving the subject or scene. Scene continuations, object or property edits, and scene or style additions collectively account for 62.5\% of all prompt pairs. Appendix~\ref{app:examples} presents representative prompt pairs for three scenarios.

\begin{table}[t]
\centering
\setlength{\tabcolsep}{3.0pt}
\begin{tabular*}{\columnwidth}{@{\extracolsep{\fill}}lrrrr@{}}
\toprule
Scenario & $N$ & $w_a$ & $w_r$ & $w_s$ \\
\midrule
Continuity & 64 & 0.55 & 0.35 & 0.10 \\
Object/property & 48 & 0.70 & 0.20 & 0.10 \\
Scene/style addition & 48 & 0.70 & 0.20 & 0.10 \\
Hard cut & 32 & 0.85 & 0.05 & 0.10 \\
Action change & 32 & 0.75 & 0.15 & 0.10 \\
Abstract morph & 16 & 0.75 & 0.10 & 0.15 \\
Local-action stress & 16 & 0.70 & 0.20 & 0.10 \\
\bottomrule
\end{tabular*}
\caption{\aris scenario distribution and score weights.}
\label{tab:aris-scenarios}
\end{table}

\paragraph{Evaluation metrics.} We evaluate each prompt switch using seven metrics across three complementary dimensions.

\emph{Prompt adoption} measures how closely the generated content follows the target prompt. We quantify absolute alignment using the post-switch CLIP similarity $C_B^{\mathrm{post}}$~\citep{clip2021}, directional alignment using CLIP-dir between the visual and textual changes induced by $A\!\rightarrow\!B$, and relative prompt preference using $\Delta\mathrm{CLIP\text{-}T}_{B-A}=C_B^{\mathrm{post}}-C_A^{\mathrm{post}}$.

\emph{Source retention} measures the preservation of visual content across the switch. DINO-corr, Layout-SSIM, and \mbox{Edge-F1} respectively assess consistency in visual features, spatial~layout, and edge structure.

\emph{Transition smoothness} characterizes temporal consistency through CSCV, defined as $1/(1+|\sigma/\mu|)$, where $\mu$ and $\sigma$ denote the mean and standard deviation of CLIP similarities between consecutive sampled frames.

\paragraph{Temporal sampling.} We uniformly sample eight of the final 24 decoded frames in each of the pre- and post-switch segments. \mbox{CLIP-dir} uses the change in mean CLIP image embeddings across the switch. To assess sustained prompt adoption, we compute $C_B^{\mathrm{post}}$ and $\Delta\mathrm{CLIP\text{-}T}_{B-A}$ on the eight post-switch frames. We average each retention metric over these frames using the last pre-switch frame as the reference. We compute CSCV over the full video with a stride of two.

\paragraph{Score aggregation.} Higher values indicate better performance for all seven metrics. We normalize each metric $m$ to $[0,1]$ using the predefined lower and upper bounds $m_{\min}$ and $m_{\max}$ reported in Table~\ref{tab:aris-bounds} (Appendix~\ref{app:protocol}).
\begin{equation}
\bar m=\operatorname{clip}\!\left(
\frac{m-m_{\min}}{m_{\max}-m_{\min}},0,1\right).
\label{eq:norm}
\end{equation}
Let $\mathcal{M}_A$ and $\mathcal{M}_R$ denote the sets of adoption and retention metrics, respectively. For prompt pair $i$, we compute the adoption, retention, and smoothness scores as
\begin{equation}
\begin{aligned}
A_i&=\frac{1}{3}\sum_{m\in\mathcal{M}_A}\bar m_i,\qquad
R_i=\frac{1}{3}\sum_{m\in\mathcal{M}_R}\bar m_i,\\
S_i&=\overline{\mathrm{CSCV}}_i.
\end{aligned}
\label{eq:axis-scores}
\end{equation}
High source retention is desirable for scene continuations but can indicate incomplete prompt adoption after a hard cut. We therefore use weights specific to scenario $c_i$ to combine the three normalized scores for prompt pair $i$, yielding
\begin{equation}
\mathrm{ARIS}_i=100\left(
w_a^{(c_i)}A_i+w_r^{(c_i)}R_i+w_s^{(c_i)}S_i\right),
\label{eq:aris}
\end{equation}
where the weights for each scenario sum to one (Table~\ref{tab:aris-scenarios}). Prompt adoption receives the largest weight in all seven scenarios, while the weight on source retention ranges from $0.05$ for hard cuts to $0.35$ for scene continuations.

The \textbf{ARIS-Score} averages $\mathrm{ARIS}_i$ over all 256 prompt pairs. The \textbf{Macro-Score} gives equal weight to each scenario by averaging the seven scenario means.

Let $\bar A$ and $\bar R$ denote the mean prompt adoption and source retention scores over all 256 prompt pairs. The \mbox{\textbf{A--R HMean}} measures their harmonic mean on a 0--100 scale, computed as $100\times 2\bar A\bar R/(\bar A+\bar R)$. The \mbox{\textbf{Worst-Scenario}} score is the lowest mean ARIS score across the seven switching scenarios.
\section{Experiments}
\label{sec:experiments}

\paragraph{Experimental setup.} We evaluate \mbox{\method} on all 256 prompt pairs in \aris using \mbox{Self-Forcing}~\citep{selfforcing2024} with \mbox{Wan2.1-T2V-1.3B}~\citep{wan2025} and LongLive~\citep{longlive2026} with its official base checkpoint and LoRA adapter. For each pair, we generate 60 latent frames, conditioning the first 30 on prompt $A$ and the remaining 30 on prompt $B$. All methods use the same decoding budget and follow the evaluation protocol in \S\ref{sec:aris}.

\paragraph{Baselines.} We compare \mbox{\method} with three baselines on each backbone. Native caching (Native) leaves the KV cache unchanged at the prompt switch. \mbox{KV-Recache} re-encodes recent frames under prompt $B$ following the cache update procedure of LongLive~\citep{longlive2026}. \mbox{Echo-Forcing}~\citep{echoforcing2026} sets token-specific decay rates based on local feature differences between scenes.

\begin{table}[t]
\centering
\setlength{\tabcolsep}{1.5pt}
\begin{tabular*}{\columnwidth}{@{\extracolsep{\fill}}llrrrr@{}}
\toprule
Backbone & Method & ARIS & Macro & \begin{tabular}[c]{@{}c@{}}A--R\\HMean\end{tabular} & Worst \\
\midrule
\multirow{4}{*}[-3pt]{Self-Forcing} & Native & 57.2 & 56.5 & \underline{56.3} & \underline{51.3} \\
\addlinespace[2pt]
 & KV-Recache & 54.9 & 54.3 & 53.7 & 49.1 \\
\addlinespace[2pt]
 & Echo-Forcing & \underline{59.0} & \underline{58.6} & 54.2 & 49.5 \\
\addlinespace[2pt]
 & \textbf{\methodabbr (ours)} & \textbf{59.2} & \textbf{58.8} & \textbf{57.3} & \textbf{51.5} \\
\midrule
\multirow{4}{*}[-3pt]{LongLive} & Native & 60.4 & 60.3 & \underline{60.3} & 47.7 \\
\addlinespace[2pt]
 & KV-Recache & 56.4 & 55.7 & 56.2 & 35.6 \\
\addlinespace[2pt]
 & Echo-Forcing & \underline{61.3} & \underline{61.3} & 57.2 & \underline{54.7} \\
\addlinespace[2pt]
 & \textbf{\methodabbr (ours)} & \textbf{62.8} & \textbf{63.0} & \textbf{61.8} & \textbf{58.6} \\
\bottomrule
\end{tabular*}
\caption{Prompt switching performance on \aris across the \mbox{Self-Forcing} and LongLive backbones. \mbox{KV-Recache} denotes LongLive's prompt switching method. ARIS averages over 256 prompt pairs, while Macro averages over seven scenarios. Worst is the lowest scenario mean. \mbox{A--R HMean} is the harmonic mean of the average prompt adoption and source retention scores. For each backbone, bold marks the best score and underlining the second best.}
\label{tab:main}
\end{table}

\begin{figure*}[t]
\centering
\includegraphics[width=\textwidth]{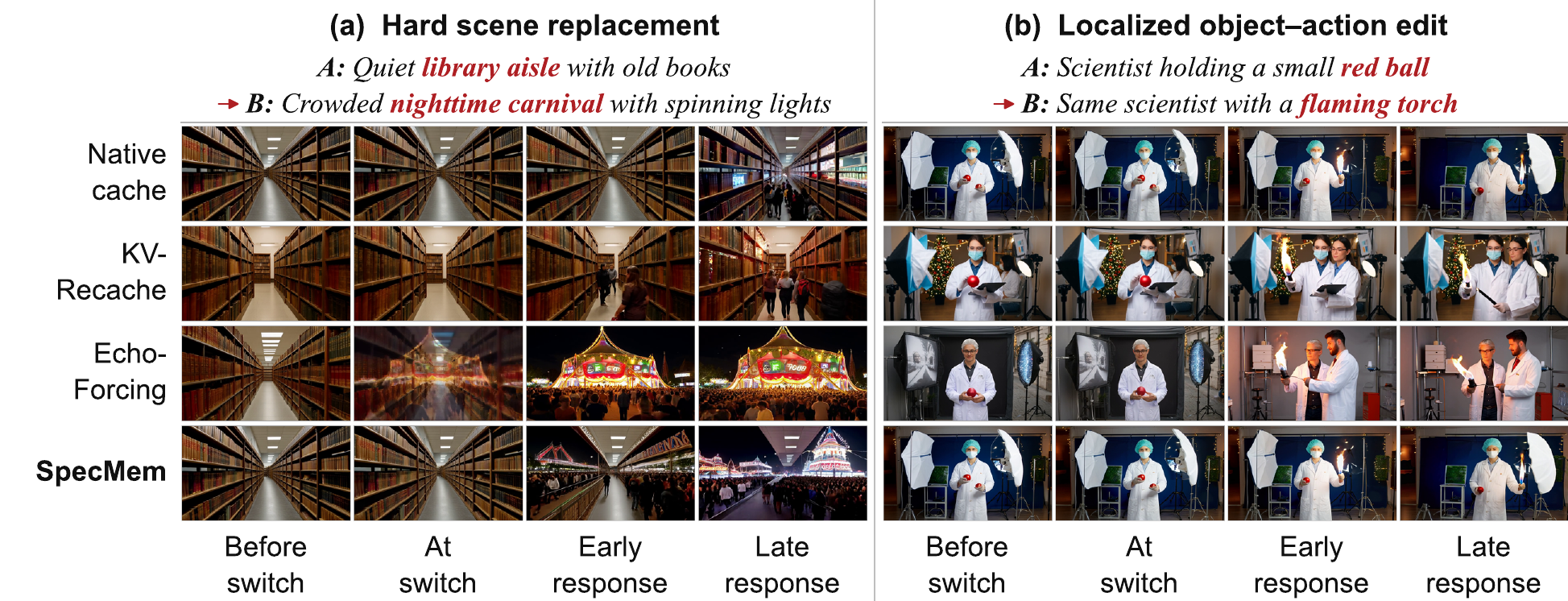}
\caption{Qualitative comparison of prompt adoption and source retention across two \aris scenarios with contrasting requirements for visual continuity. (a) In the hard cut, the prompt switches from a library to a nighttime carnival. (b) In the localized edit, prompts $A$ and $B$ describe the same scientist holding a red ball and a flaming torch, respectively. \methodabbr denotes \method. Columns show frames before and at the prompt switch, followed by early and late responses.}
\label{fig:montage}
\end{figure*}

\paragraph{Main results.} As shown in Table~\ref{tab:main}, \mbox{\method} ranks first on all four metrics on both backbones. Relative to native caching, it improves the ARIS score by $2.0$ points on Self-Forcing and $2.4$ points on LongLive. When all seven scenarios receive equal weight, the gains increase to $2.3$ and $2.7$ points in Macro-Score, respectively.

Similar ARIS scores can mask differences in the balance between prompt adoption and source retention. On both backbones, \mbox{Echo-Forcing} improves ARIS over native caching but yields a lower \mbox{A--R HMean}. \mbox{\method} is the only method to improve both metrics. Relative to \mbox{Echo-Forcing}, it improves \mbox{A--R HMean} by $3.1$ points on Self-Forcing and $4.5$ points on LongLive, with corresponding gains of $2.0$ and $3.9$ points in Worst-Scenario score. This trade-off is particularly important for localized action edits, where the model must generate the requested action while preserving the subject and surrounding scene. On Self-Forcing, for example, \mbox{\method} leads \mbox{Echo-Forcing} by $5.5$ points on local-action stress cases despite a difference of \mbox{only $0.2$ points in overall ARIS.}

\paragraph{Scenario-wise analysis.} To assess the consistency of these gains across switching scenarios, we examine the \mbox{scenario-level} ARIS scores of all four methods. On Self-Forcing, \mbox{\method} closely matches native caching across five scenarios that require varying degrees of visual continuity, with absolute ARIS differences below $0.2$ points. For scene continuations, \mbox{\method} outperforms \mbox{Echo-Forcing} by $3.3$ points. Appendix~\ref{app:results} reports scores by evaluation \mbox{dimension and switching scenario.}

On hard cuts, \mbox{\method} achieves ARIS scores of $67.2$ on \mbox{Self-Forcing} and $66.6$ on LongLive, compared with native caching ($51.3$ and $47.7$), \mbox{KV-Recache} ($49.1$ and $35.6$), and \mbox{Echo-Forcing} ($79.3$ and $79.1$). This variation across scenarios is consistent with the semantic gate in Eq.~(\ref{eq:semantic-gate}). For similar prompts, spectral gains remain close to one, preserving visual context. As semantic distance increases, stronger attenuation of high frequencies in \sink and low frequencies in \oldA reduces the influence of the previous scene.

\paragraph{Qualitative results.} We further compare how the four methods balance prompt adoption and source retention across representative switching scenarios. The transition from a library to a nighttime carnival in Figure~\ref{fig:montage}(a) illustrates how persistent scene structure can hinder prompt adoption. Native and \mbox{KV-Recache} retain the bookshelves even as a crowd appears. \mbox{\method} progressively replaces the shelves with illuminated carnival stalls, achieving an ARIS score of $78.7$ compared with $75.0$ for \mbox{Echo-Forcing}.

Localized object editing requires selective retention of visual context. In Figure~\ref{fig:montage}(b), the prompt change is confined to the object held by the scientist. Both \mbox{KV-Recache} and \mbox{Echo-Forcing} alter the scene composition by introducing a second person. \mbox{\method} generates the requested flaming torch while preserving the scientist's appearance and the studio layout. The resulting ARIS score of $83.5$ matches that of native caching and exceeds those of \mbox{both KV-Recache and Echo-Forcing}.
\section{Conclusion and Limitations}
\label{sec:conclusion}

We uncover a \emph{spectral division of labor} among memory sources in autoregressive
video diffusion, revealing distinct contributions of persistent and recent memory
to global scene structure and local visual detail. Building on this finding, we
introduce \mbox{\method}, a training-free approach that extends KV cache management
from temporal selection to spatial frequency control. By selectively modulating
the frequency components of cached values according to memory source and semantic
distance between prompts, \mbox{\method} controls the influence of historical
visual information without modifying the pretrained model or introducing
additional denoising steps.

We further introduce \aris, a scenario-stratified benchmark that weights
prompt adoption, source retention, and transition smoothness according to
the visual continuity requirements of each switching scenario.
\mbox{\method} achieves the highest ARIS scores on both \mbox{Self-Forcing} and
LongLive, outperforming native caching by $2.0$ and $2.4$ points, respectively.
These results highlight the importance of selectively preserving historical
visual information to balance prompt responsiveness and temporal consistency.
More broadly, our findings establish spatial frequency as a complementary
dimension to temporal position in the design of memory management strategies
for \mbox{autoregressive video generation}.

\paragraph{Limitations.} Our evaluation covers two autoregressive video diffusion
models based on the Wan architecture, with the spectral analysis conducted on
\mbox{Self-Forcing}. Future work could investigate the generality of the observed
spectral specialization across architectures, extend cache control to successive
prompt switches, and assess \mbox{perceptual quality through human evaluation}.

\clearpage
\bibliography{aaai2027}

\begin{thebibliography}{30}
\providecommand{\natexlab}[1]{#1}

\bibitem[{Cai et~al.(2025)Cai, Cun, Li, Liu, Zhang, Zhang, Shan, and Yue}]{ditctrl2024}
Cai, M.; Cun, X.; Li, X.; Liu, W.; Zhang, Z.; Zhang, Y.; Shan, Y.; and Yue, X. 2025.
\newblock DiTCtrl: Exploring Attention Control in Multi-Modal Diffusion Transformer for Tuning-Free Multi-Prompt Longer Video Generation.
\newblock In \emph{Proceedings of the IEEE/CVF Conference on Computer Vision and Pattern Recognition}, 7763--7772.

\bibitem[{Cao et~al.(2023)Cao, Wang, Qi, Shan, Qie, and Zheng}]{masactrl2023}
Cao, M.; Wang, X.; Qi, Z.; Shan, Y.; Qie, X.; and Zheng, Y. 2023.
\newblock MasaCtrl: Tuning-Free Mutual Self-Attention Control for Consistent Image Synthesis and Editing.
\newblock In \emph{Proceedings of the IEEE/CVF International Conference on Computer Vision}, 22560--22570.

\bibitem[{Chen et~al.(2024)Chen, Mart{\'i}~Mons{\'o}, Du, Simchowitz, Tedrake, and Sitzmann}]{diffusionforcing2024}
Chen, B.; Mart{\'i}~Mons{\'o}, D.; Du, Y.; Simchowitz, M.; Tedrake, R.; and Sitzmann, V. 2024.
\newblock Diffusion Forcing: Next-token Prediction Meets Full-Sequence Diffusion.
\newblock In \emph{Advances in Neural Information Processing Systems}, volume~37, 24081--24125.

\bibitem[{Cong et~al.(2024)Cong, Xu, Simon, Chen, Ren, Xie, Perez-Rua, Rosenhahn, Xiang, and He}]{flatten2024}
Cong, Y.; Xu, M.; Simon, C.; Chen, S.; Ren, J.; Xie, Y.; Perez-Rua, J.-M.; Rosenhahn, B.; Xiang, T.; and He, S. 2024.
\newblock FLATTEN: Optical Flow-Guided Attention for Consistent Text-to-Video Editing.
\newblock In \emph{International Conference on Learning Representations}.

\bibitem[{Geyer et~al.(2024)Geyer, Bar-Tal, Bagon, and Dekel}]{tokenflow2024}
Geyer, M.; Bar-Tal, O.; Bagon, S.; and Dekel, T. 2024.
\newblock TokenFlow: Consistent Diffusion Features for Consistent Video Editing.
\newblock In \emph{International Conference on Learning Representations}.

\bibitem[{Henschel et~al.(2025)Henschel, Khachatryan, Poghosyan, Hayrapetyan, Tadevosyan, Wang, Navasardyan, and Shi}]{streamingt2v2025}
Henschel, R.; Khachatryan, L.; Poghosyan, H.; Hayrapetyan, D.; Tadevosyan, V.; Wang, Z.; Navasardyan, S.; and Shi, H. 2025.
\newblock {StreamingT2V}: Consistent, Dynamic, and Extendable Long Video Generation from Text.
\newblock In \emph{Proceedings of the IEEE/CVF Conference on Computer Vision and Pattern Recognition}, 2568--2577.

\bibitem[{Hertz et~al.(2023)Hertz, Mokady, Tenenbaum, Aberman, Pritch, and Cohen-Or}]{prompttoprompt2023}
Hertz, A.; Mokady, R.; Tenenbaum, J.; Aberman, K.; Pritch, Y.; and Cohen-Or, D. 2023.
\newblock Prompt-to-Prompt Image Editing with Cross-Attention Control.
\newblock In \emph{International Conference on Learning Representations}.

\bibitem[{Huang et~al.(2025)Huang, Li, He, Zhou, and Shechtman}]{selfforcing2024}
Huang, X.; Li, Z.; He, G.; Zhou, M.; and Shechtman, E. 2025.
\newblock Self Forcing: Bridging the Train-Test Gap in Autoregressive Video Diffusion.
\newblock In \emph{Advances in Neural Information Processing Systems}, volume~38, 167283--167308.

\bibitem[{Huang et~al.(2024)Huang, He, Yu, Zhang, Si, Jiang, Zhang, Wu, Jin, Chanpaisit, Wang, Chen, Wang, Lin, Qiao, and Liu}]{vbench2023}
Huang, Z.; He, Y.; Yu, J.; Zhang, F.; Si, C.; Jiang, Y.; Zhang, Y.; Wu, T.; Jin, Q.; Chanpaisit, N.; Wang, Y.; Chen, X.; Wang, L.; Lin, D.; Qiao, Y.; and Liu, Z. 2024.
\newblock {VBench}: Comprehensive Benchmark Suite for Video Generative Models.
\newblock In \emph{Proceedings of the IEEE/CVF Conference on Computer Vision and Pattern Recognition}, 21807--21818.

\bibitem[{Huang et~al.(2026)Huang, Zhang, Xu, He, Yu, Dong, Ma, Chanpaisit, Si, Jiang, Wang, Chen, Chen, Wang, Lin, Qiao, and Liu}]{vbenchlong2024}
Huang, Z.; Zhang, F.; Xu, X.; He, Y.; Yu, J.; Dong, Z.; Ma, Q.; Chanpaisit, N.; Si, C.; Jiang, Y.; Wang, Y.; Chen, X.; Chen, Y.-C.; Wang, L.; Lin, D.; Qiao, Y.; and Liu, Z. 2026.
\newblock {VBench++}: Comprehensive and Versatile Benchmark Suite for Video Generative Models.
\newblock \emph{IEEE Transactions on Pattern Analysis and Machine Intelligence}, 48(3): 3268--3285.

\bibitem[{Kara et~al.(2024)Kara, Kurtkaya, Yesiltepe, Rehg, and Yanardag}]{rave2024}
Kara, O.; Kurtkaya, B.; Yesiltepe, H.; Rehg, J.~M.; and Yanardag, P. 2024.
\newblock RAVE: Randomized Noise Shuffling for Fast and Consistent Video Editing with Diffusion Models.
\newblock In \emph{Proceedings of the IEEE/CVF Conference on Computer Vision and Pattern Recognition}, 6507--6516.

\bibitem[{Kim et~al.(2024)Kim, Kang, Choi, and Han}]{fifodiffusion2024}
Kim, J.; Kang, J.; Choi, J.; and Han, B. 2024.
\newblock {FIFO-Diffusion}: Generating Infinite Videos from Text Without Training.
\newblock In \emph{Advances in Neural Information Processing Systems}, volume~37, 89834--89868.

\bibitem[{Li et~al.(2024{\natexlab{a}})Li, Ma, Yang, and Yang}]{vidtome2024}
Li, X.; Ma, C.; Yang, X.; and Yang, M.-H. 2024{\natexlab{a}}.
\newblock VidToMe: Video Token Merging for Zero-Shot Video Editing.
\newblock In \emph{Proceedings of the IEEE/CVF Conference on Computer Vision and Pattern Recognition}, 7486--7495.

\bibitem[{Li et~al.(2024{\natexlab{b}})Li, Huang, Yang, Venkitesh, Locatelli, Ye, Cai, Lewis, and Chen}]{snapkv2024}
Li, Y.; Huang, Y.; Yang, B.; Venkitesh, B.; Locatelli, A.; Ye, H.; Cai, T.; Lewis, P.; and Chen, D. 2024{\natexlab{b}}.
\newblock SnapKV: LLM Knows What You Are Looking for Before Generation.
\newblock In \emph{Advances in Neural Information Processing Systems}, volume~37, 22947--22970.

\bibitem[{Liu et~al.(2024{\natexlab{a}})Liu, Zhang, Li, Lin, and Jia}]{videop2p2024}
Liu, S.; Zhang, Y.; Li, W.; Lin, Z.; and Jia, J. 2024{\natexlab{a}}.
\newblock Video-P2P: Video Editing with Cross-Attention Control.
\newblock In \emph{Proceedings of the IEEE/CVF Conference on Computer Vision and Pattern Recognition}, 8599--8608.

\bibitem[{Liu et~al.(2024{\natexlab{b}})Liu, Cun, Liu, Wang, Zhang, Chen, Liu, Zeng, Chan, and Shan}]{evalcrafter2024}
Liu, Y.; Cun, X.; Liu, X.; Wang, X.; Zhang, Y.; Chen, H.; Liu, Y.; Zeng, T.; Chan, R.; and Shan, Y. 2024{\natexlab{b}}.
\newblock EvalCrafter: Benchmarking and Evaluating Large Video Generation Models.
\newblock In \emph{Proceedings of the IEEE/CVF Conference on Computer Vision and Pattern Recognition}, 22139--22149.

\bibitem[{Liu et~al.(2023{\natexlab{a}})Liu, Li, Ren, Gao, Li, Chen, Sun, and Hou}]{fetv2023}
Liu, Y.; Li, L.; Ren, S.; Gao, R.; Li, S.; Chen, S.; Sun, X.; and Hou, L. 2023{\natexlab{a}}.
\newblock FETV: A Benchmark for Fine-Grained Evaluation of Open-Domain Text-to-Video Generation.
\newblock In \emph{Advances in Neural Information Processing Systems}, volume~36, 62352--62387.

\bibitem[{Liu et~al.(2023{\natexlab{b}})Liu, Desai, Liao, Wang, Xie, Xu, Kyrillidis, and Shrivastava}]{scissorhands2023}
Liu, Z.; Desai, A.; Liao, F.; Wang, W.; Xie, V.; Xu, Z.; Kyrillidis, A.; and Shrivastava, A. 2023{\natexlab{b}}.
\newblock Scissorhands: Exploiting the Persistence of Importance Hypothesis for LLM KV Cache Compression at Test Time.
\newblock In \emph{Advances in Neural Information Processing Systems}, volume~36, 52342--52364.

\bibitem[{Lu et~al.(2024)Lu, Liang, Zhu, and Yang}]{freelong2024}
Lu, Y.; Liang, Y.; Zhu, L.; and Yang, Y. 2024.
\newblock FreeLong: Training-Free Long Video Generation with SpectralBlend Temporal Attention.
\newblock In \emph{Advances in Neural Information Processing Systems}, volume~37, 131434--131455.

\bibitem[{Lu et~al.(2026)Lu, Yang, Koniusz, Song, and Yang}]{fademem2026}
Lu, Y.; Yang, J.; Koniusz, P.; Song, Y.; and Yang, Y. 2026.
\newblock FadeMem: Distance-Aware Memory Consolidation for Autoregressive Video Diffusion.
\newblock \emph{arXiv preprint arXiv:2606.10671}.

\bibitem[{{Meta AI}(2024)}]{moviegenbench2024}
{Meta AI}. 2024.
\newblock Movie Gen Video Bench.
\newblock \url{https://github.com/facebookresearch/MovieGenBench}.
\newblock Prompt suite released with the Movie Gen technical report.

\bibitem[{Qi et~al.(2023)Qi, Cun, Zhang, Lei, Wang, Shan, and Chen}]{fatezero2023}
Qi, C.; Cun, X.; Zhang, Y.; Lei, C.; Wang, X.; Shan, Y.; and Chen, Q. 2023.
\newblock FateZero: Fusing Attentions for Zero-Shot Text-Based Video Editing.
\newblock In \emph{Proceedings of the IEEE/CVF International Conference on Computer Vision}, 15932--15942.

\bibitem[{Qiu et~al.(2024)Qiu, Xia, Zhang, He, Wang, Shan, and Liu}]{freenoise2024}
Qiu, H.; Xia, M.; Zhang, Y.; He, Y.; Wang, X.; Shan, Y.; and Liu, Z. 2024.
\newblock FreeNoise: Tuning-Free Longer Video Diffusion via Noise Rescheduling.
\newblock In \emph{International Conference on Learning Representations}.

\bibitem[{Radford et~al.(2021)Radford, Kim, Hallacy, Ramesh, Goh, Agarwal, Sastry, Askell, Mishkin, Clark, Krueger, and Sutskever}]{clip2021}
Radford, A.; Kim, J.~W.; Hallacy, C.; Ramesh, A.; Goh, G.; Agarwal, S.; Sastry, G.; Askell, A.; Mishkin, P.; Clark, J.; Krueger, G.; and Sutskever, I. 2021.
\newblock Learning Transferable Visual Models From Natural Language Supervision.
\newblock In \emph{Proceedings of the 38th International Conference on Machine Learning}, volume 139 of \emph{Proceedings of Machine Learning Research}, 8748--8763.

\bibitem[{{Wan Team} et~al.(2025){Wan Team}, Wang, Ai, Wen, Mao, Xie, Chen, Yu, Zhao, Yang et~al.}]{wan2025}
{Wan Team}; Wang, A.; Ai, B.; Wen, B.; Mao, C.; Xie, C.-W.; Chen, D.; Yu, F.; Zhao, H.; Yang, J.; et~al. 2025.
\newblock Wan: Open and Advanced Large-Scale Video Generative Models.
\newblock \emph{arXiv preprint arXiv:2503.20314}.

\bibitem[{Wu et~al.(2023)Wu, Ge, Wang, Lei, Gu, Shi, Hsu, Shan, Qie, and Shou}]{tuneavideo2023}
Wu, J.~Z.; Ge, Y.; Wang, X.; Lei, S.~W.; Gu, Y.; Shi, Y.; Hsu, W.; Shan, Y.; Qie, X.; and Shou, M.~Z. 2023.
\newblock Tune-A-Video: One-Shot Tuning of Image Diffusion Models for Text-to-Video Generation.
\newblock In \emph{Proceedings of the IEEE/CVF International Conference on Computer Vision}, 7623--7633.

\bibitem[{Wu et~al.(2026)}]{echoforcing2026}
Wu, M.; et~al. 2026.
\newblock Echo-Forcing: A Scene Memory Framework for Interactive Long Video Generation.
\newblock \emph{arXiv preprint arXiv:2605.16003}.

\bibitem[{Xiao et~al.(2024)Xiao, Tian, Chen, Han, and Lewis}]{streamingllm2023}
Xiao, G.; Tian, Y.; Chen, B.; Han, S.; and Lewis, M. 2024.
\newblock Efficient Streaming Language Models with Attention Sinks.
\newblock In \emph{International Conference on Learning Representations}.

\bibitem[{Yang et~al.(2026)Yang, Huang, Chu, Xiao, Zhao, Wang, Li, Xie, Chen, Lu, Han, and Chen}]{longlive2026}
Yang, S.; Huang, W.; Chu, R.; Xiao, Y.; Zhao, Y.; Wang, X.; Li, M.; Xie, E.; Chen, Y.; Lu, Y.; Han, S.; and Chen, Y. 2026.
\newblock {LongLive}: Real-time Interactive Long Video Generation.
\newblock In \emph{International Conference on Learning Representations}.

\bibitem[{Zhang et~al.(2023)Zhang, Sheng, Zhou, Chen, Zheng, Cai, Song, Tian, R{\'e}, Barrett, Wang, and Chen}]{h2o2023}
Zhang, Z.; Sheng, Y.; Zhou, T.; Chen, T.; Zheng, L.; Cai, R.; Song, Z.; Tian, Y.; R{\'e}, C.; Barrett, C.; Wang, Z.; and Chen, B. 2023.
\newblock {H$_2$O}: Heavy-Hitter Oracle for Efficient Generative Inference of Large Language Models.
\newblock In \emph{Advances in Neural Information Processing Systems}, volume~36, 34661--34710.

\end{thebibliography}

\onecolumn
\appendix
\raggedbottom
\setlength{\multicolsep}{6pt plus 1pt minus 1pt}
\setlength{\premulticols}{30pt}
\setlength{\postmulticols}{10pt}
\newenvironment{apptext}{\begin{multicols}{2}\raggedcolumns}{\end{multicols}}
\newcommand{\appsection}[2]{%
  \refstepcounter{section}%
  \section*{\label{app:#1}Appendix \thesection. #2}}
\newcommand{\appsubsection}[2]{%
  \refstepcounter{subsection}%
  \subsection*{\label{app:#1}\thesubsection\quad #2}}
\appsection{probe}{Spectral Analysis Protocol and Additional Statistics}\par\medskip
\noindent\begin{minipage}{\textwidth}
\centering
\begingroup
\small
\setlength{\tabcolsep}{2.6pt}
\setlength{\aboverulesep}{1.3pt}
\setlength{\belowrulesep}{2pt}
\renewcommand{\arraystretch}{1.18}
\newcommand{\panelname}[1]{\textbf{#1}\par\smallskip}
\begin{minipage}[t]{0.474\linewidth}
\centering
\panelname{(a) Head-level spectral specialization}
\setlength{\tabcolsep}{1.9pt}
\begin{tabular*}{\linewidth}{@{\extracolsep{\fill}}lcc@{\hskip 13pt}lcc@{}}
\toprule
Head & DC gap & Sink mass & Head & DC gap & Sink mass \\
\cmidrule(r{12.8pt}){1-3}\cmidrule(l{0pt}){4-6}
L21H04 & $+0.3832$ & 0.1728 & L23H11 & $+0.3171$ & 0.2872 \\
L07H08 & $+0.3605$ & 0.7038 & L23H05 & $+0.3109$ & 0.3216 \\
L23H09 & $+0.3204$ & 0.3172 & L22H08 & $+0.3086$ & 0.1767 \\
\bottomrule
\end{tabular*}
\end{minipage}\hfill
\begin{minipage}[t]{0.474\linewidth}
\centering
\panelname{(b) Spatial attention concentration}
\begin{tabular*}{\linewidth}{@{\extracolsep{\fill}}lccc@{}}
\toprule
Source & Uniformity & 95\% CI & Effective tokens \\
\midrule
Sink & 0.0364 & [0.0355, 0.0374] & 56.8 \\
Recent & 0.0178 & [0.0167, 0.0190] & 27.8 \\
Self & 0.0260 & [0.0250, 0.0271] & 40.6 \\
\bottomrule
\end{tabular*}
\end{minipage}\par\medskip
\panelname{(c) Denoising dynamics}
\begin{tabular*}{\linewidth}{@{\extracolsep{\fill}}lccccc@{}}
\toprule
Timestep & DC gap & 95\% CI & Sink mass & Recent mass & Self mass \\
\midrule
1000 & 0.116 & [0.111, 0.121] & 0.1997 & 0.1472 & 0.4447 \\
938 & 0.135 & [0.129, 0.141] & 0.2021 & 0.1544 & 0.4305 \\
833 & 0.144 & [0.138, 0.150] & 0.2005 & 0.1528 & 0.4316 \\
625 & 0.148 & [0.142, 0.155] & 0.1960 & 0.1443 & 0.4441 \\
0 & 0.154 & [0.148, 0.160] & 0.1711 & 0.1088 & 0.5334 \\
\bottomrule
\end{tabular*}\par
\endgroup
\captionsetup{position=bottom,skip=6pt}
\captionof{table}{Spectral specialization and spatial attention patterns across memory sources in Self-Forcing. (a)~The six heads with the largest DC gaps between \sink and \recent. (b)~Within-frame attention uniformity and effective token counts by memory source. (c)~Evolution of the DC gap and attention allocation throughout denoising, from $t=1000$ (noisiest) to $t=0$ (clean). Brackets~denote 95\% bootstrap confidence intervals across 100 prompts.}
\label{tab:probe-diagnostics}\par\medskip
\end{minipage}\par
\begin{apptext}
\begingroup
\setlength{\abovedisplayskip}{5pt}
\setlength{\belowdisplayskip}{5pt}
\paragraph{Analysis setup.} We probe the spatiotemporal distribution of attention in Self-Forcing across all 30 transformer layers and 12 heads per layer. Following the generation protocol in Section~\ref{sec:analysis}, we generate 84 latent frames for each of the 100 MovieGenVideoBench prompts using a common initial noise realization. For each autoregressive block, we compute attention between the 1,560 spatial queries of its final latent frame and all visible keys. We record source-specific attention mass at every block and measure the DC fraction and participation ratio at three blocks starting at latent frame indices 24, 42, and 66.

\paragraph{Head and layer aggregation.} We characterize spectral specialization at the head level using the DC gap defined in Section~\ref{sec:analysis}. Figure~\ref{fig:mechanism}(a) highlights heads with a DC gap exceeding 0.25 and a \sink attention mass exceeding 0.10. Averaging over all 60 heads in the hotspot layers $\mathcal{L}_{\mathrm{hot}}=\{18,21,22,23,24\}$ yields a mean DC gap of 0.154 (95\% CI $[0.148, 0.160]$) at the final denoising step. For analyses of attention allocation and spatial concentration, we use the extended layer set $\mathcal{L}_{\mathrm{anchor}}=\mathcal{L}_{\mathrm{hot}}\cup\{7\}$. \mbox{Table~\ref{tab:probe-diagnostics}(a)} reports the six heads with the largest DC gaps and their corresponding \sink attention mass.

\paragraph{Spatial attention concentration.} To characterize the spatial distribution of attention within each source frame, we normalize the attention weights over its spatial tokens. For a given query and attention head, let $a_j$ denote the attention weight assigned to the $j$-th token of a source frame. The normalized attention distribution and its \mbox{participation ratio (PR) are given by}
\begin{equation}
p_j=\frac{a_j}{\sum_{k=1}^{N}a_k},
\qquad
\operatorname{PR}(p)=\frac{1}{\sum_{j=1}^{N}p_j^2},
\label{eq:participation-ratio}
\end{equation}
where $N=1{,}560$ is the number of spatial tokens per frame. The participation ratio quantifies the effective \mbox{spatial} \mbox{support} of attention, ranging from 1 to $N$. We define \mbox{attention} uniformity as $U(p)=\operatorname{PR}(p)/N$, with larger values \mbox{indicating more diffuse attention.}

For each memory source, we average $U$ over queries, followed by an attention-mass-weighted average across source frames and heads. We then average over the sampled blocks and layers in $\mathcal{L}_{\mathrm{anchor}}$. The resulting effective token counts are 56.8 for \sink, 27.8 for \recent, and 40.6 for \selfmem \mbox{(Table~\ref{tab:probe-diagnostics}(b))}. Averaging the $\mathit{sink}/\mathit{recent}$ ratio across prompts yields \mbox{$2.16\times$ (95\% CI $[2.08\times,2.24\times]$).}

\paragraph{Statistical estimation.} We use prompts as the independent units of statistical analysis. For each autoregressive block, we measure motion magnitude as the mean absolute difference between its final two latent frames. To account for variations in motion magnitude across videos, we stratify blocks into within-prompt motion quintiles. For each memory source, we compute the mean attention mass within each quintile and the Pearson correlation between motion magnitude and attention mass across blocks. We then average these prompt-level estimates over the 100 prompts.

For all analyses in this section, we construct 95\% confidence intervals using 5,000 bootstrap resamples of the 100 prompts with replacement. The interval bounds correspond to the 2.5th and 97.5th percentiles of the \mbox{resulting distribution of sample means.}

\paragraph{Denoising dynamics.} As shown in Table~\ref{tab:probe-diagnostics}(c), the DC gap between \sink and \recent increases monotonically across the five sampled timesteps. By $t=625$, it has risen from 0.116 to 0.148, accounting for approximately 85\% of the total increase. Over the same interval, the attention mass assigned to \selfmem remains relatively stable. Between $t=625$ and $t=0$, it rises sharply from 0.4441 to 0.5334, while attention to both historical memory sources declines. Spectral specialization thus strengthens progressively, whereas attention shifts toward the current block \mbox{predominantly during final refinement.}
\par
\endgroup
\end{apptext}

\clearpage
\appsection{temporal}{Temporal Frequency Analysis of Attention Allocation}\par\medskip
\noindent\begin{minipage}{\textwidth}
\centering
\begingroup
\small
\setlength{\tabcolsep}{2.6pt}
\setlength{\aboverulesep}{1.7pt}
\setlength{\belowrulesep}{2pt}
\renewcommand{\arraystretch}{1.15}
\begin{tabular*}{\linewidth}{@{\extracolsep{\fill}}lccc@{}}
\toprule
Temporal measure & Sink & Recent & Self \\
\midrule
Frame difference & $+0.305\;[0.253, 0.356]$ & $-0.344\;[-0.380, -0.308]$ & $+0.390\;[0.341, 0.438]$ \\
Dynamic energy $E_{\mathrm{dyn}}$ & $+0.032\;[-0.041, 0.109]$ & $+0.065\;[0.004, 0.123]$ & $+0.322\;[0.277, 0.368]$ \\
High-frequency fraction $\rho_{\mathrm{HF}}$ & $+0.098\;[0.026, 0.170]$ & $+0.009\;[-0.044, 0.058]$ & $+0.088\;[0.019, 0.156]$ \\
\bottomrule
\end{tabular*}\par
\endgroup
\captionsetup{position=bottom,skip=6pt}
\captionof{table}{Correlations between temporal dynamics and attention allocation across memory sources. Each entry reports the mean within-prompt Pearson correlation between a temporal measure and the attention mass assigned to each source at the final denoising step. Brackets denote 95\% bootstrap confidence intervals across 100 prompts.}
\label{tab:tfft}\par\medskip
\end{minipage}\par
\begin{apptext}
\begingroup
\setlength{\abovedisplayskip}{5pt}
\setlength{\belowdisplayskip}{5pt}
\paragraph{Temporal spectral analysis.} The frame-to-frame differences used in Section~\ref{sec:analysis} depend on both the amplitude and frequency of temporal variations in video latents. We therefore use windowed Fourier analysis to relate attention allocation to dynamic energy and its distribution across frequencies. For each generation block, we consider a causal window of 12 clean latent frames ending at the final frame of the block, corresponding to approximately three seconds of video. We subtract the temporal mean, apply a Hann window, and compute the discrete Fourier transform along the temporal axis. Summing the squared magnitudes of the Fourier coefficients across channels and spatial locations yields the temporal power spectrum $P_k$, where $k$ indexes the \mbox{nonnegative temporal frequencies.}

\paragraph{Spectral measures and statistical estimation.} We define dynamic energy $E_{\mathrm{dyn}}$ as the total power across the six non-DC frequency bins and the high-frequency fraction $\rho_{\mathrm{HF}}$ as the proportion of this power in the two highest frequency bins,\looseness=-1
\begin{equation}
E_{\mathrm{dyn}}=\sum_{k=1}^{6}P_k,\qquad
\rho_{\mathrm{HF}}=\frac{P_5+P_6}{E_{\mathrm{dyn}}}.
\label{eq:temporal-measures}
\end{equation}
\noindent At the final denoising step, we average the attention mass assigned to each memory source over all heads in the layers $\mathcal{L}_{\mathrm{anchor}}$. For each prompt, we compute the Pearson correlation between each spectral measure and each source-specific attention mass across generation blocks. We report mean correlations across 100 prompts with 95\% confidence intervals \mbox{estimated via prompt-level bootstrap.}

\paragraph{Attention allocation across temporal frequencies.} As shown in Table~\ref{tab:tfft}, attention to \selfmem correlates positively with both frame-to-frame differences ($r=0.390$) and dynamic energy ($r=0.322$), indicating greater reliance on the current block as motion intensity increases. Attention to \recent exhibits a negative correlation with frame-to-frame differences ($r=-0.344$) but only a weak association with dynamic energy ($r=0.065$). The high-frequency fraction $\rho_{\mathrm{HF}}$ shows weak positive correlations with attention to \sink and \selfmem. Although the \recent readout contributes relatively more high-frequency spatial detail than the \sink readout (Section~\ref{sec:analysis}), the attention mass assigned to \recent is nearly uncorrelated with the proportion of dynamic energy at \mbox{high temporal frequencies ($r=0.009$).}
\par
\endgroup
\end{apptext}

\appsection{maps}{Spatial Attention Patterns across Memory Sources}\par\medskip
\noindent\begin{minipage}{\textwidth}
\centering
\includegraphics[width=.955\linewidth]{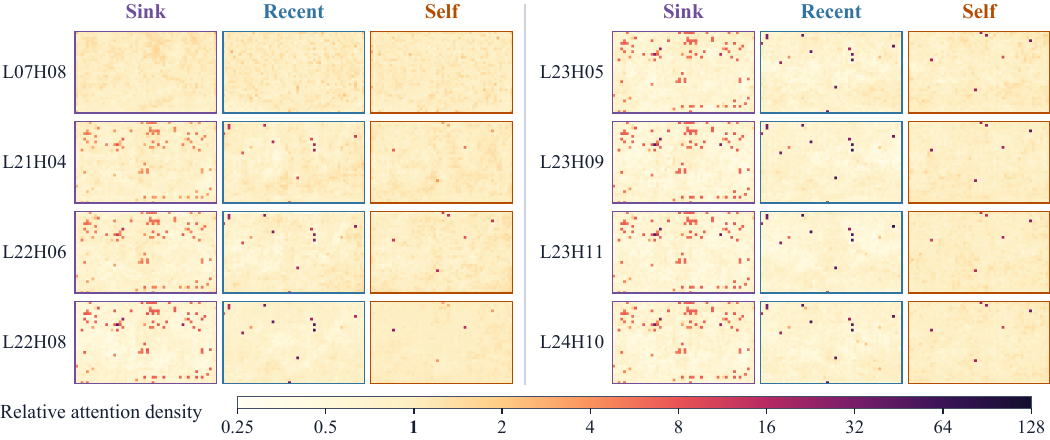}\par
\captionsetup{position=bottom,skip=5pt,justification=raggedright}
\captionof{figure}{Head-wise spatial specialization of attention across memory sources. Across the six selected \mbox{heads in layers 22--24}, \sink attention exhibits broader spatial coverage than \recent attention, whereas L07H08 displays \mbox{nearly uniform attention within each source.} Colors encode relative attention density $1{,}560\,\bar{p}_{h,g}(j)$ on a \mbox{shared logarithmic scale,} with unity corresponding to a uniform distribution.}
\label{fig:attention-maps}

\end{minipage}\par
\clearpage
\begin{apptext}
\paragraph{Attention map construction.} We examine whether individual attention heads consistently exhibit more diffuse spatial attention to \sink than to \recent. To this end, we construct token-level attention maps for eight representative heads identified through the DC gap analysis in Section~\ref{sec:analysis}, including L22H06 shown in Figure~\ref{fig:mechanism}(b). We use five prompts from MovieGenVideoBench and extract attention weights at the final denoising step of the block starting at latent frame 42. For each query token, we normalize the attention weights over the 1,560 spatial positions within each source frame. We then average the resulting distributions across query tokens, frames within each memory source, and prompts to obtain a $30\times52$ attention map $\bar{p}_{h,g}$ for each head $h$ and memory source $g$. While Appendix~\ref{app:probe} aggregates query-level participation ratios, here we compute $\mathrm{PR}(\bar{p}_{h,g})$ using Eq.~\eqref{eq:participation-ratio} to quantify the effective spatial support of \mbox{each aggregated attention map.}

\paragraph{Head-wise spatial specialization.} As shown in Table~\ref{tab:head-support}, the spatial attention patterns observed in Figure~\ref{fig:mechanism}(b) are consistent across the six selected heads in layers 22--24. The effective token count for \sink ranges from $2.01\times$ to $3.22\times$ that for \recent, indicating \mbox{substantially broader spatial coverage.}\par
\noindent The attention maps in Figure~\ref{fig:attention-maps} further illustrate this distinction, with \sink attention distributed across a wide range of spatial positions and \recent attention concentrated around localized peaks. L07H08 exhibits a distinct pattern. \mbox{Despite} its large DC gap and substantial attention mass assigned to \sink (Table~\ref{tab:probe-diagnostics}(a)), its attention maps are nearly uniform across all three memory sources, with effective token counts exceeding 1,480 out of 1,560 spatial positions. These observations distinguish two complementary dimensions of memory retrieval, namely the spatial distribution of attention within each source and the allocation of \mbox{attention mass across sources.}
\par\bigskip
\noindent\begin{minipage}{\columnwidth}
\centering
\begingroup
\small
\setlength{\tabcolsep}{2.6pt}
\setlength{\aboverulesep}{1.7pt}
\setlength{\belowrulesep}{2pt}
\renewcommand{\arraystretch}{1.25}
\begin{tabular*}{\linewidth}{@{\extracolsep{\fill}}lrrrr@{}}
\toprule
Head & Sink & Recent & Self & Sink/Recent\\
\midrule
L07H08 & 1497.0 & 1488.8 & 1495.2 & $1.01\times$ \\
L21H04 & 966.2 & 692.9 & 1449.2 & $1.39\times$ \\
L22H06 & 721.9 & 349.3 & 1020.9 & $2.07\times$ \\
L22H08 & 366.3 & 182.0 & 1029.6 & $2.01\times$ \\
L23H05 & 486.1 & 164.2 & 590.3 & $2.96\times$ \\
L23H09 & 314.3 & 114.1 & 452.3 & $2.75\times$ \\
L23H11 & 302.7 & 94.1 & 814.8 & $3.22\times$ \\
L24H10 & 402.9 & 128.0 & 577.6 & $3.15\times$ \\
\bottomrule
\end{tabular*}\par
\endgroup
\captionsetup{position=bottom,skip=6pt}
\captionof{table}{Effective spatial support of attention across eight selected heads. We report the participation ratio $\mathrm{PR}(\bar{p}_{h,g})$ of each aggregated attention map in Figure~\ref{fig:attention-maps}. The final column gives the ratio of \sink to \recent effective token counts.}
\label{tab:head-support}
\end{minipage}
\end{apptext}

\bigskip
\appsection{rope}{Role of Rotary Position Embeddings in Memory Retrieval}\par\bigskip
\noindent\begin{minipage}{\textwidth}
\centering
\begingroup
\small
\setlength{\tabcolsep}{2.6pt}
\setlength{\aboverulesep}{1.7pt}
\setlength{\belowrulesep}{2pt}
\renewcommand{\arraystretch}{1.25}
\begin{tabular*}{\linewidth}{@{\extracolsep{\fill}}lccc@{}}
\toprule
Metric & Layer set & With RoPE & Without RoPE \\
\midrule
Sink uniformity & $\mathcal{L}_{\mathrm{anchor}}$ & $0.0372\;[0.0352, 0.0393]$ & $0.2115\;[0.2002, 0.2242]$ \\
Recent uniformity & $\mathcal{L}_{\mathrm{anchor}}$ & $0.0172\;[0.0141, 0.0210]$ & $0.1788\;[0.1668, 0.1917]$ \\
Sink/Recent uniformity ratio & $\mathcal{L}_{\mathrm{anchor}}$ & $2.3425\;[1.9964, 2.6719]$ & $1.1893\;[1.1337, 1.2456]$ \\
DC gap (Sink $-$ Recent) & $\mathcal{L}_{\mathrm{hot}}$ & $0.1478\;[0.1289, 0.1680]$ & $0.0916\;[0.0584, 0.1248]$ \\
\bottomrule
\end{tabular*}\par
\endgroup
\captionsetup{position=bottom,skip=6pt}
\captionof{table}{Effect of RoPE on spatial attention uniformity and the DC gap at the final denoising step. We ablate RoPE only in the attention probe. We report means and 95\% bootstrap confidence intervals across 10 prompts. The Sink/Recent \mbox{uniformity ratio is computed within each prompt before averaging.}}
\label{tab:rope}\par\bigskip
\end{minipage}\par
\smallskip
\begin{apptext}
\begingroup
\setlength{\abovedisplayskip}{5pt}
\setlength{\belowdisplayskip}{5pt}
\paragraph{Experimental setup.} We investigate how rotary position embeddings (RoPE) influence the spatial distribution of attention and the spectral specialization of memory readouts. We retain RoPE throughout video generation and recompute attention for analysis under two configurations. Given a query $q_i$ and a key $k_j$ at positions $i$ and $j$, respectively, the attention \mbox{logits with and without RoPE are}
\begin{equation}
\label{eq:rope-probe}
\ell_{ij}^{\mathrm{RoPE}} = \frac{q_i^\top R_i^\top R_j k_j}{\sqrt{d}},\qquad
\ell_{ij}^{\mathrm{w/o\ RoPE}} = \frac{q_i^\top k_j}{\sqrt{d}},
\end{equation}
where $R_i$ and $R_j$ denote the position-dependent rotation matrices and $d$ is the attention head dimension. Both configurations share the same visible tokens and value representations. \par\endgroup
\begingroup
\noindent We conduct the comparison on the first ten prompts from the MovieGenVideoBench subset used in Section~\ref{sec:analysis}, with a fixed random seed of 42. At the final denoising step of the block starting at latent frame 42, we measure the DC gap over $\mathcal{L}_{\mathrm{hot}}$ and attention uniformity over $\mathcal{L}_{\mathrm{anchor}}$, following the \mbox{aggregation protocol in Appendix~\ref{app:probe}.}

\paragraph{Spatial attention and spectral specialization.} As shown in Table~\ref{tab:rope}, removing RoPE from the attention computation increases the spatial uniformity of both \sink and \recent attention. The increase is proportionally greater for \recent, reducing the mean $\mathit{sink}/\mathit{recent}$ uniformity ratio from 2.34 to 1.19. The DC gap decreases by 38\%, from 0.1478 to 0.0916, yet remains significantly positive (95\% CI $[0.0584, 0.1248]$). RoPE thus reinforces the spectral division of labor between \sink and \recent, which persists even when the rotary term is removed from the attention logits.
\par
\endgroup
\end{apptext}

\clearpage
\appsection{aris}{ARIS-256 Evaluation Protocol and Detailed Results}\par\medskip
\begin{apptext}
\appsubsection{protocol}{Evaluation Protocol}
\paragraph{Metric implementation.} We use CLIP ViT-B/32 to extract $\ell_2$-normalized image and text embeddings for evaluating prompt adoption and transition smoothness. \mbox{CLIP-dir} measures the cosine similarity between the shift in mean image embeddings sampled near the end of each segment and the corresponding shift in text embeddings. CSCV uses the same image encoder to compute cosine similarities between successive frames sampled at \mbox{regular intervals throughout the video.}

We assess source retention at three complementary levels of visual representation. DINO-corr captures feature-level consistency through the cosine similarity between \mbox{[CLS]} token representations extracted by DINO ViT-B/16. To quantify structural preservation, we compute Layout-SSIM on grayscale frames and Edge-F1 on binary edge maps extracted using the Canny detector with thresholds of 100 and 200.
\par
\paragraph{Metric normalization.} To account for differences in scale across evaluation metrics, we normalize each metric to $[0,1]$ using the predefined bounds in Table~\ref{tab:aris-bounds} and the clipped linear transformation in Eq.~(\ref{eq:norm}). These bounds remain fixed across all methods, backbones, and switching scenarios. On this common scale, scenario-specific weights reflect the distinct evaluation priorities of each switching scenario (Table~\ref{tab:aris-scenarios}).
\par\medskip
\noindent\begin{minipage}{\columnwidth}
\centering
\begingroup
\small
\setlength{\tabcolsep}{2.6pt}
\setlength{\aboverulesep}{1.7pt}
\setlength{\belowrulesep}{2pt}
\renewcommand{\arraystretch}{1.25}
\begin{tabular*}{\linewidth}{@{\extracolsep{\fill}}llrr@{}}
\toprule
Dimension & Metric & $m_{\min}$ & $m_{\max}$ \\
\midrule
\multirow{3}{*}{Adoption} & $C_B^{\mathrm{post}}$ & $0.10$ & $0.40$ \\
 & CLIP-dir & $-0.10$ & $0.45$ \\
 & $\Delta\mathrm{CLIP\text{-}T}_{B-A}$ & $-0.05$ & $0.08$ \\
\midrule
\multirow{3}{*}{Retention} & DINO-corr & $0.00$ & $1.00$ \\
 & Layout-SSIM & $0.00$ & $0.85$ \\
 & Edge-F1 & $0.00$ & $0.45$ \\
\midrule
Smoothness & CSCV & $0.93$ & $1.00$ \\
\bottomrule
\end{tabular*}\par
\endgroup
\captionsetup{position=bottom,skip=6pt}
\captionof{table}{Metric-specific normalization bounds for the three evaluation dimensions of \mbox{ARIS-256}.}
\label{tab:aris-bounds}
\end{minipage}
\end{apptext}

\setlength{\multicolsep}{10pt}
\appsubsection{results}{Detailed Benchmark Results}
\par\medskip
\noindent\begin{minipage}{\textwidth}
\centering
\captionsetup{position=bottom,skip=6pt}
\setlength{\tabcolsep}{2.6pt}
\setlength{\aboverulesep}{1.7pt}
\setlength{\belowrulesep}{2pt}
\renewcommand{\arraystretch}{1.23}
\begingroup
\small
\begin{tabular*}{\linewidth}{@{\extracolsep{\fill}}lcccccc@{}}
\toprule
& \multicolumn{3}{c}{Self-Forcing} & \multicolumn{3}{c}{LongLive} \\
\cmidrule(lr){2-4}\cmidrule(lr){5-7}
Method & Adoption & Retention & Smoothness & Adoption & Retention & Smoothness \\
\midrule
Native & 49.7 & 65.0 & 87.8 & 51.3 & 73.2 & 89.3 \\
KV-Recache & 48.6 & 60.1 & 86.3 & 47.5 & 68.8 & 92.3 \\
Echo-Forcing & 55.9 & 52.7 & 78.4 & 56.1 & 58.3 & 85.5 \\
\methodabbr (ours) & 52.5 & 63.1 & 84.9 & 54.6 & 71.1 & 86.3 \\
\midrule
Stale-V Flush & 57.2 & 41.3 & 59.1 & --- & --- & --- \\
\bottomrule
\end{tabular*}\par
\endgroup
\captionof{table}{Mean scores (0--100) for prompt adoption, source retention, and transition smoothness across all 256 prompt pairs in \aris. The Stale-V Flush control is evaluated only on Self-Forcing. Reported gains are computed from unrounded scores.}\par\label{tab:aris-dimensions}\end{minipage}\par
\begin{apptext}
\paragraph{Performance across evaluation dimensions.} To characterize the trade-off between prompt responsiveness and visual continuity, we examine the three evaluation dimensions of \aris across both backbones (Table~\ref{tab:aris-dimensions}). Relative to native caching, \method improves prompt adoption by 2.8 points on Self-Forcing and 3.3 points on LongLive. Compared with Echo-Forcing, \method achieves substantially higher source retention, with gains of 10.4 and 12.7 points, respectively, while also improving transition smoothness on both backbones. These results suggest that frequency-selective memory retention mitigates the trade-off between prompt adoption and source retention by preserving visual cues essential to continuity while attenuating historical features that interfere with adaptation to the target prompt.
\end{apptext}

\noindent\begin{minipage}{\textwidth}\centering
\captionsetup{position=bottom,skip=6pt}
\setlength{\tabcolsep}{2.6pt}
\setlength{\aboverulesep}{1.7pt}
\setlength{\belowrulesep}{2pt}
\renewcommand{\arraystretch}{1.23}
\begingroup
\small
\begin{tabular*}{\linewidth}{@{\extracolsep{\fill}}lrcccccccc@{}}
\toprule
 & & \multicolumn{4}{c}{Self-Forcing} & \multicolumn{4}{c}{LongLive} \\
\cmidrule(lr){3-6}\cmidrule(lr){7-10}
Scenario & $N$ & Native & KV-Recache & Echo-Forcing & \methodabbr & Native & KV-Recache & Echo-Forcing & \methodabbr \\
\midrule
Continuity & 64 & \textbf{59.7} & 57.4 & 56.4 & \textbf{59.7} & \textbf{64.2} & 60.1 & 59.0 & \textbf{64.2} \\
Object/property & 48 & 58.4 & 58.2 & \textbf{60.3} & 58.4 & \textbf{63.6} & 62.1 & 63.3 & \textbf{63.6} \\
Scene/style addition & 48 & \textbf{59.0} & 53.5 & 56.0 & 58.9 & \textbf{59.3} & 58.5 & 57.3 & \textbf{59.3} \\
Hard cut & 32 & 51.3 & 49.1 & \textbf{79.3} & 67.2 & 47.7 & 35.6 & \textbf{79.1} & 66.6 \\
Action change & 32 & 54.1 & \textbf{54.5} & 52.3 & 54.1 & \textbf{58.7} & 56.0 & 54.7 & 58.6 \\
Abstract morph & 16 & 51.3 & 50.3 & 49.5 & \textbf{51.5} & \textbf{62.7} & 57.2 & 57.9 & 62.3 \\
Local-action stress & 16 & \textbf{61.9} & 56.8 & 56.3 & 61.8 & 66.1 & 60.4 & 57.9 & \textbf{66.3} \\
\bottomrule
\end{tabular*}\par
\endgroup
\captionof{table}{Mean ARIS scores by switching scenario. $N$ denotes the number of prompt pairs. Bold indicates the highest score for each scenario and backbone, including ties at the reported precision.}
\label{tab:aris-types}\par\medskip
\end{minipage}\par
\clearpage
\setlength{\multicolsep}{6pt}
\begin{apptext}
\paragraph{Scenario-level performance.} We further examine how cache management strategies perform across switching scenarios with varying requirements for visual continuity (\mbox{Table~\ref{tab:aris-types}}). For scene continuations, object or property edits, and scene or style additions, \method matches native caching to \mbox{within 0.1 point on both backbones.} Its largest advantage over Echo-Forcing occurs consistently in local-action stress cases, with gains of 5.5 points on Self-Forcing and 8.4 points on LongLive. These gains highlight the importance of selective memory retention in interactive video generation, where localized semantic changes must be accommodated while preserving global visual continuity.

\paragraph{Effect of cache flushing.} To examine the contribution of pre-switch short-term memory to visual continuity, we evaluate an additional control, Stale-V Flush, on Self-Forcing across all 256 prompt pairs. At the prompt switch, this control zeros the cached value vectors in \oldA while preserving all keys and the persistent \sink memory. As shown in \mbox{Table~\ref{tab:aris-dimensions}}, Stale-V Flush increases prompt adoption from 49.7 to 57.2 relative to native caching, but reduces source retention from 65.0 to 41.3 and transition smoothness from 87.8 to 59.1. \method achieves substantially higher retention and smoothness scores of 63.1 and 84.9, respectively. The substantial degradation in source retention and transition smoothness despite an intact \sink highlights the distinct contribution of short-term memory to visual continuity. This finding is consistent with the spectral division of labor identified in Section~\ref{sec:analysis}, where local visual detail from recent memory complements the global scene structure \mbox{preserved by persistent memory.}
\end{apptext}

\bigskip
\noindent\begin{minipage}{\textwidth}
\appsection{examples}{Representative Prompt Pairs in \aris}
\noindent Figure~\ref{fig:prompt-pairs} presents representative prompt pairs from three \aris scenarios with distinct requirements for visual continuity. While scene continuation preserves the ongoing motion with subtle variations, local-action stress requires the model to modify fine-grained hand movements within a localized region while preserving the subject's appearance and the global spatial layout. Hard cuts require a complete replacement of the source scene, prioritizing adaptation to the target prompt over visual continuity.
\par\bigskip
\centering
\includegraphics[width=.965\linewidth]{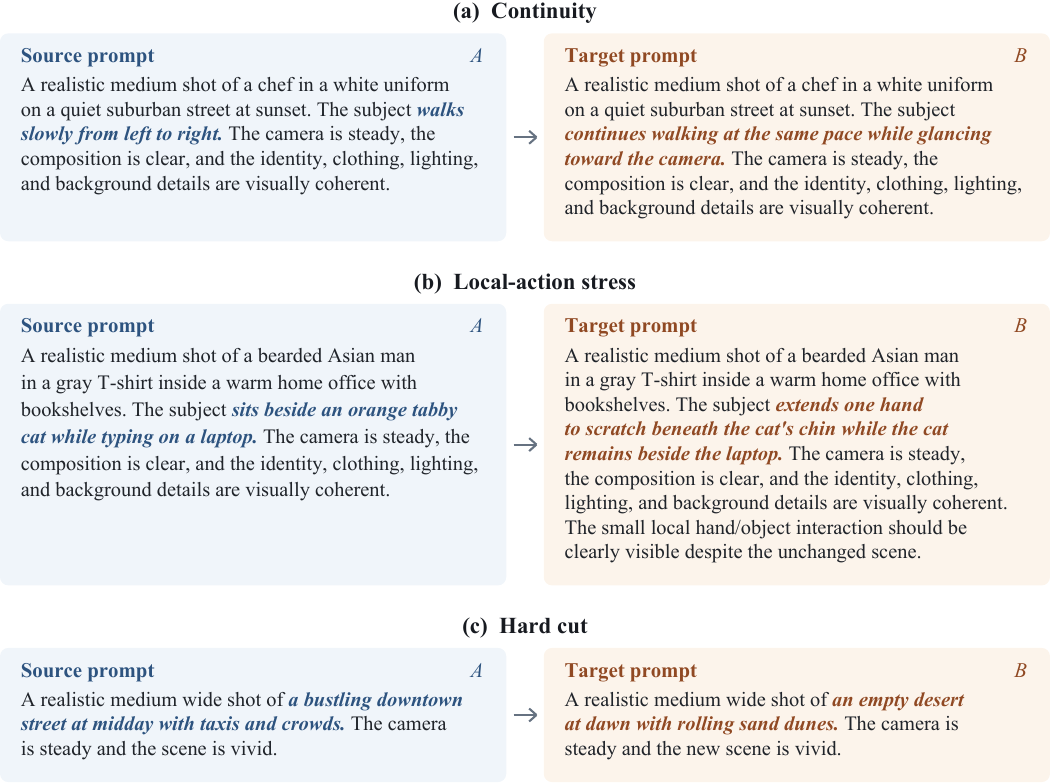}\par
\captionsetup{position=bottom,skip=7pt}
\captionof{figure}{Representative prompt pairs for (a) scene continuation, (b) local-action stress, and (c) hard cut in \aris. Blue and orange highlight the relevant semantic cues in the source prompt $A$ and target prompt $B$, respectively.}
\label{fig:prompt-pairs}
\end{minipage}\par

\end{document}